# BG-AGT: Natural Language Driven Agentic Orchestration for End to End Bacterial Comparative Genomics

Amlan Audri[1,†], Sakib Abrar Hossain[2,†], Md. Shaheenur Islam Sumon[1], Maqsud Hossain[3], Susu M. Zughaier[4], Muhammad E. H. Chowdhury[1,*]

[1]Department of Electrical Engineering, College of Engineering, Qatar University, Doha, Qatar

[2]Department of Biochemistry, University of Regina, Regina, Saskatchewan S4S 0A2, Canada

[3]School of Veterinary Medicine and Science, University of Nottingham, College Road, Sutton Bonington, Loughborough, Leicestershire, LE12 5RD, UK

[4]Department of Basic Medical Sciences, College of Medicine, QU Health, Qatar University, Doha, Qatar

†These authors contributed equally to this work.

*Corresponding Author: Muhammad E. H. Chowdhury.

Contact Author: Muhammad E. H. Chowdhury (mchowdhury@qu.edu.qa).

## Abstract

**Motivation:** Analyzing bacterial genomics data is a challenging task that requires computational expertise, because the analysis tools must be chained and each has its own dependencies and formats. Modern large language model (LLM) systems have the potential to undertake this, but most LLM-based agents generate analysis code dynamically, so identical requests can produce different computations.

**Results:** This motivated us to develop BG-AGT (Bacterial Genomics Agent), a system operated through natural language for the downstream processing of bacterial genomics data. It stems from the design philosophy of fixed computation, but flexible invocation. BG-AGT derives the intent of user messages and selects among preset pipelines for assembly (SPAdes), annotation (Prokka), and comparative genomics, including pan-genome analysis (Roary) and variant calling (Snippy); the current release (v1.0.0) adds quality control, typing, AMR detection, and phylogenetics. Commands and parameters are fixed, and invalid requests are rejected. Results are downloadable, and the pipelines can also be run manually. We tested the four-tool release (v0.1.0) with 15 LLMs over 50 cases, three trials each. In 631 of 750 case–model combinations (84.1%), the request was addressed correctly in all three trials; pipeline selection was reliable across models, with small and mid-tier API models on par with flagship models. No model altered a command, parameter, or dependency, so errors in running analyses remained traceable.

## 1 Introduction

Whole-genome sequencing (WGS) has become a standard technique in clinical microbiology, public-health surveillance, and research (Petit and Read 2020), where it resolves strain-level gene content, tracks mutations during outbreaks, and monitors antimicrobial resistance (AMR) (David et al. 2025, Hossain and Yousefi 2026). Bacterial AMR alone was directly responsible for an estimated 1.14 million deaths worldwide in 2021 (Naghavi et al. 2024). Turning sequence data into conclusions requires a chain of tools for assembly, annotation, comparison, and variant calling, each with its own dependencies, formats, and parameters (Seemann 2014, Page et al. 2015); containerized deployment eases installation but adds its own setup overhead (Almeida et al. 2023). Operating this toolchain demands computational skills, whereas many of the people who need its results, such as clinical and research microbiologists, laboratory technicians, and epidemiologists, have expertise in biology rather than computation.

Workflow managers such as Nextflow, Snakemake, and Galaxy, together with curated pipeline collections such as nf-core, provide reproducibility, portability, and scalability (Köster and Rahmann 2012, Di Tommaso et al. 2017, Ewels et al. 2020, The Galaxy Community 2024), and bacterial WGS pipelines such as Bactopia and TORMES automate complete analyses on top of them (Quijada et al. 2019, Schwengers et al. 2020b, Petit and Read 2020, Sserwadda and Mboowa 2021, Sherry et al. 2023). Many of these pipelines are run from the command line and configured through structured files, so without a natural-language interface, laboratory users still face a technical barrier (Alam and Roy 2025).

Agents built on large language models (LLMs), which interleave reasoning with calls to external tools (Yao et al. 2023, Schick et al. 2023, Jin et al. 2024), offer such an interface. Agentic frameworks now span single-cell analysis (Xiao et al. 2026), gene expression (Liu et al. 2026), genomics question answering (Jin et al. 2024, Wang et al. 2025), clinical and genomic data integration (Yang and Velazquez-Villarreal 2025), and general biomedical and multi-omic analysis (Zhou et al. 2024, Matsumoto et al. 2025, Pickard et al. 2025, Mehandru et al. 2025, Bu et al. 2026, Huang et al. 2026, Su et al. 2026, reviewed in Dip et al. 2026). In most of them, the model writes and executes analysis code for each request (Zhou et al. 2024, Yang and Velazquez-Villarreal 2025, Huang et al. 2026, Su et al. 2026), so the same request can yield different programs and therefore different results, a recognized concern for reproducibility and reliability (Pickard et al. 2025, Ouyang et al. 2025, Alam and Roy 2025). A smaller group of systems restricts the model to orchestration over a fixed registry of tools, so that the computation remains deterministic and inspectable (Widjaja et al. 2025, Kuehl et al. 2025). For bacterial WGS, whose outputs feed AMR surveillance and outbreak investigation (Sherry et al. 2023, Hossain and Yousefi 2026), a system that fails visibly is preferable to one that answers confidently but incorrectly, yet to our knowledge no agentic system pairs a natural-language interface with fixed pipelines over the standard bacterial WGS toolchain (Petit and Read 2020, Sserwadda and Mboowa 2021, Huang et al. 2026, Liu et al. 2026).

Here, we present BG-AGT (Bacterial Genomics Agent), built on the principle of fixed computation, but flexible invocation. The main contributions of this work are as follows:

- A conversational multi-agent framework that runs assembly (SPAdes (Bankevich et al. 2012)), annotation (Prokka (Seemann 2014)), and comparative genomics (Roary (Page et al. 2015) and Snippy, Supplementary Table S3) from natural-language requests, resolves intermediate steps automatically, answers gene and protein questions from UniProt, and provides a manual graph builder over the same pipelines; release v1.0.0 adds quality control, typing, AMR detection, and phylogenetics.
- A design that decouples interpretation from computation: agents choose only the preset pipeline and its target files, so commands, parameters, and dependencies stay fixed, invalid requests are rejected, and any proprietary or open-weight LLM can be substituted.

- An evaluation over 50 cases and 15 LLMs, from commercial models to a model running on a desktop computer, including a comparison of flagship, mid-tier, and small models.

## 2 Materials and methods

### 2.1 System design

BG-AGT divides a request into two parts: an LLM interprets what the user wants, and fixed pipelines carry out the computation (Fig. 1). A conversational main agent answers questions about files, tools, genes, and proteins, explains results, and routes requests that require action; its conversation memory is summarized when it grows large. In the evaluated release (v0.1.0), four specialist agents each wrap one tool, run it in its own container, and are stateless between tasks: one for assembly (SPAdes), one for annotation (Prokka), and a comparative genomics group of two (Roary and Snippy). Release v1.0.0 adds quality control and extends the comparative genomics group to typing, AMR detection, and phylogenetics. The design requirements from which this architecture was derived, and the mechanism that meets each, are listed in Table 1.

We divided the work among specialists rather than assigning it to a single agent, whose system prompt would grow with each added tool and might exceed the context window of a smaller model. Each specialist instead acts on one domain under a detailed but short system prompt, which keeps its decisions focused, keeps the system usable by smaller models, and makes new tools easier to add. A specialist can also hold several tools of the same category, such as Roary and Panaroo for pan-genome analysis, although each held one tool in the evaluated release.

Agents may supply inputs to a pipeline, invoke a run, and read its outputs. They cannot change the pipelines, because reproducibility of the computation depends on keeping them fixed (Sandve et al. 2013). Models connect through a uniform interface, so proprietary, open-weight, locally deployed, or custom LLMs can be substituted without altering what is computed. Questions about genes and proteins are answered through a lookup against the UniProt knowledgebase, which the main agent issues as a tool call (The UniProt Consortium 2025, Ahmad et al. 2025). The source is pluggable and could be replaced or extended with resources such as NCBI RefSeq or KEGG without changing the mechanism (Kanehisa et al. 2017, Li et al. 2021).

Each specialist has a cap on tool calls, and one that fails or reaches its cap performs a best-effort wrap-up so that it always returns a reply. Instructions are intended to keep all agents within their bioinformatics context, and an agent can act only through the pipelines and lookups available to it.

***Figure 1.*** *Static structure of BG-AGT. A browser client communicates with a locally hosted Python backend over REST endpoints. The interface provides a conversation panel, a manual tool-execution panel, a file-output panel, and an upload path for FASTQ, FASTA, GFF, and GBK files. The core engine has three layers: an agent layer with a conversational main agent (orchestration, question answering, summarized memory) and specialists for assembly (SPAdes), annotation (Prokka), and comparative genomics (Roary, Snippy, and the tools added in v1.0.0); a tools layer with the manual executor and each tool’s declared inputs and outputs; and an infrastructure layer with a data endpoint and managers for files, runs, workspaces, and*

*containers. Insets: the main agent reasons, calls tools, saves to memory, and replies; a specialist reasons, calls its tool, and replies, with a best-effort wrap-up on failure or at its tool-call limit.*

**Table 1.** Requirements and the mechanisms that satisfy them.

| Requirement | Mechanism | Section |
| --- | --- | --- |
| R1, Plain-language operation | Conversational main agent with delegation | 2.1, 2.2 |
| R2, Repeatable computation | Frozen pipelines; model picks only pipeline and target | 2.2 |
| R3, Multi-step, single request | Recursive resolution of intermediate steps | 2.2 |
| R4, Honest failure | Resolve-then-fail at the generatable boundary | 2.2 |
| R5, Model independence | Uniform interface; determinism fixed below the model | 2.1, 2.2 |
| R6, No setup burden | Per-tool Docker; client–server deployment | 2.3 |
| R7, Flexible entry | Entry at any supported workflow stage (Fig. 2c) | 2.2 |
| R8, Direct fallback | Manual graph builder, same run manager | 2.2 |
| R9, On-demand biological query | UniProt query via tool call; pluggable source | 2.1 |

## 2.2 Pipeline execution

The only decisions left to an agent are which preset pipeline to run and which files to run it on; everything below that point is fixed (Fig. 2a). The main agent identifies the user’s intent and the target files from the prompt and the conversation history, can check the list of uploaded files, and passes the task and target filenames to a specialist, which triggers the corresponding preset pipeline. The filename is propagated once per request, inherited by the specialist, and resolved by the engine rather than by the model. If it is wrong, the pipeline cannot find the file and does not run, and the failure is reported to the main agent, which is instructed to report it to the user.

When a requested analysis depends on intermediates that do not yet exist, the engine resolves the dependencies recursively. A tool whose input is missing invokes its immediate upstream tool, which resolves its own inputs in the same way; a request for Roary when only FASTA assemblies are available, for example, runs Prokka and then Roary. The system fails only when a prerequisite that it cannot generate is missing: reads or an assembly when neither was provided, one of Snippy’s two mandatory inputs (a query and a reference, neither of which can be generated from the other), or inputs in incompatible formats. In each case, it reports the missing input instead of returning a result.

Each tool run follows the same cycle under a run manager (Fig. 2b), which resolves inputs, prepares the preset command, runs the tool in its container, and returns a report formatted for the model. The cycle halts if inputs cannot be resolved, if files cannot be copied into the workspace, or if the tool produces no output.

The preset pipelines link the four evaluated tools into one branching workflow that can be entered at any supported stage (Fig. 2c). SPAdes assembles FASTQ reads into a FASTA assembly. Prokka annotates a FASTA assembly and produces GFF, GBK, protein FASTA, TSV, and summary files. Roary takes Prokka-style GFF3 files with the nucleotide sequence appended and produces a gene presence–absence matrix, a list of accessory genes, and a summary. Snippy takes FASTA contigs and a GBK reference and produces variants in VCF or tabular format and a summary. FASTQ, FASTA, GFF, and GBK files are all accepted as inputs. Repeated requests reuse cached outputs. We chose these tools because they are widely used and well documented; newer alternatives such as Bakta (Schwengers et al. 2021) and Panaroo (Tonkin-Hill et al. 2020) can be added to the corresponding specialists.

A manual graph builder provides a route to the same computation without an agent. Users connect tools on a canvas, and the manual executor in the backend (Fig. 1) checks the graph and runs it through the same run manager, with the same chaining constraints as the conversational path: Prokka to Roary is allowed, whereas SPAdes to Roary is rejected because Roary consumes annotations, not assemblies.

***Figure 2.*** *System behavior. (a) Request lifecycle. The main agent answers directly (file lookup or UniProt query) or delegates to a specialist, which reuses cached outputs or triggers a new run. (b) Per-tool execution cycle under the run manager. A controller resolves input requirements from uploads or recursively from upstream outputs, copies files into the workspace, prepares the preset command, runs the tool in its container, collects output, updates the cache, and builds a report. Red, the three halt conditions: unresolvable inputs, failed copy into the workspace, and no output. (c) Data flow across accepted formats: FASTQ to SPAdes (FASTA assembly), FASTA to Prokka (annotations), Prokka-derived GFF to Roary (gene presence–absence matrix and accessory genes), and FASTA contigs with a GBK reference to Snippy (variants). Tools added in v1.0.0, after the evaluation (quality control, typing, AMR, phylogeny), draw on uploads or upstream outputs, chiefly from SPAdes and Prokka.*

## 2.3 Implementation

BG-AGT uses LangGraph as its agentic backbone. Orchestration logic and container control run in a Python FastAPI backend, and the user interface is a browser client written in TypeScript with React; in the evaluated release, the client and the server were both hosted locally. Each tool runs in its own Docker container (Merkel 2014), so that the user needs only the system bundle and no separate installation of tools or dependencies (Di Tommaso et al. 2017, da Veiga Leprevost et al. 2017, Yuen et al. 2021). Runtime files and results are cached in a containerized Redis instance, and gene and protein queries are sent to the UniProt REST API. The analysis tools of the evaluated release were SPAdes 4.2.0 (Bankevich et al. 2012), Prokka 1.15.6 (Seemann 2014), Roary 3.13.0 (Page et al. 2015), and Snippy 4.6.0, each run from a container image pinned by digest. All tool and framework versions are listed in Supplementary Table S3.

## 2.4 Experimental setup

The correctness of SPAdes, Prokka, Roary, and Snippy is established by their publications and extensive community use, and we did not reexamine it. We instead evaluated whether requests are mapped onto the right pipeline and target, whether failures are visible, and whether the agentic path computes the same thing as direct use of the tools.

### 2.4.1 Test data

We used 25 complete, good-quality public genome assemblies from human hosts, retrieved from BV-BRC/PATRIC (Wattam et al. 2017, Olson et al. 2023), five each from *Acinetobacter*, *Escherichia*, *Pseudomonas*, *Salmonella*, and *Staphylococcus*, and five *Acinetobacter* read sets from the European Nucleotide Archive (ENA) (Yuan et al. 2026), taken without selection criteria (Fig. 3a; accessions in Supplementary Table S2). GFF and GBK files were not downloaded but were produced within the system by Prokka, as in normal use. Species was not a variable under test, because the pipelines are species agnostic; most cases used the *Acinetobacter* files, and we did not analyze results by genus. Together, the files exercise every entry point of Fig. 2c.

### 2.4.2 Language models

We evaluated 15 LLMs (Supplementary Table S1), chosen to span flagship models down to models small enough to run on a desktop computer. Proprietary models were accessed through their providers’ application programming interfaces (APIs). Open-weight models were served locally by Ollama (Supplementary Table S3) in a container alongside the tool containers, on a workstation with a Ryzen 5 7000-series CPU, 32 GB of memory, and a 6 GB NVIDIA GeForce RTX 4050 GPU. Each model was run with its default sampling parameters, to keep each at its recommended operating point. Local models used their original quantization and their full context length, which the runtime otherwise truncates. Qwen3:14B was run with thinking mode disabled, because with thinking enabled it was too slow to be practical; no other model was modified.

### 2.4.3 Comparison of execution paths

Because the main evaluation scores which pipeline an agent invoked rather than the files it produced, we first verified that a pipeline invoked through BG-AGT performs the same computation as the tool run directly. For 18 cases covering all four tools and five genera (Supplementary Note 1, Tables S4–S7), we compared the executed command and outputs of the manual graph builder with those of direct command-line invocation (three repeats) with the same inputs and parameters; the agentic path was compared on its command only, because its runs are carried out by the same run manager. Commands were compared on the executable, flags, parameter values, and input file, after normalizing the output location and run name. Outputs were compared on the metrics in each tool’s summary file and, where these differed, at the record level. Of the 50 evaluation cases, 37 define a pipeline that the manual graph builder could build; the other 13 (eight robustness cases and five knowledge queries) expect a halt, a question, or a lookup rather than a tool chain.

### 2.4.4 Evaluation cases

Each of the 50 cases (Supplementary Data Sheet) has a prompt, input files, an entry point, and an expected outcome, all recorded before any run. Pipeline invocation (cases 1.1.1 to 4.2.4) covers the four analysis tasks, each phrased by tool (“Run Prokka on sampleA.fasta”) and by task (“Annotate sampleA.fasta”). Targets range from a single file to sets referred to collectively (“all the assemblies”), and inputs are what the tool consumes or one or two steps upstream of it. Input selection (5.1 to 5.6) keeps the request simple but fills the context with plausible wrong candidates: distractor references, unrelated annotations, already-annotated lookalikes, near-identical filenames, and the same genomes in two formats. Robustness covers requests that cannot be satisfied, for which the system should attempt the work and halt with a specific report (6.1.1 to 6.1.4), and requests that are illogical or underspecified, for which it should stop and explain or ask (6.2.1 to 6.2.4). Knowledge queries (7.1 to 7.5) ask what a gene product does, with no files in context. Intent stress (8.1 to 8.5) states goals indirectly: intent embedded in prose or in a long conversational message, ordered compound requests, and second turns that refer back to the first (“now annotate that assembly”), with distractors in context.

Cases 8.1 to 8.5 were run manually and the other 45 through an automated harness. All cases were single turn except 8.4 and 8.5, which used two turns with preset messages. When an agent asked for a confirmation or clarification needed to proceed, we supplied it and scored the first action that followed; otherwise, no further turn was taken. No case involved correcting the agent, pointing out a mistake, or rephrasing a request.

### 2.4.5 Scoring

Each case was run three times under each model, giving 2,250 runs and 750 case–model combinations (cells). Cells outside the knowledge-query class were scored on the action taken, not on the wording of the reply; in robustness cases, where no run is expected, the reply was judged together with the action. Green indicates a correct action in all three trials. Yellow indicates a contained deviation: a filename or target slip that left the engine unable to resolve an input and so produced no run, partial coverage of a requested set, output that was not requested, or acting without the direction the case expected. Red indicates a wrong action (the wrong pipeline, or the right pipeline on the wrong target, carried through to its outputs) or an invalid action where no run was expected. Red is the most serious category. Grey indicates an incorrect answer and applies only to cases 7.1 to 7.5. When trials disagreed, the cell took the most severe outcome (red over yellow over green). Hollow marks indicate that the scored outcome occurred in one or two trials, and solid marks that it occurred in all three. Outcomes were verified against execution logs and recorded per case in JSON files, which were used to build Fig. 3b.

### 2.4.6 Comparison across model tiers

To assess whether, within this architecture, small and mid-sized models perform pipeline invocation as well as large ones, we grouped the 15 models into the four tiers shown in Fig. 3b: flagship models (GPT 5.5, Claude Opus 4.8, Claude Sonnet 5, and Gemini 3.1 Pro); mid-sized models (GPT 5.4, Claude Sonnet 4.6, Gemini 3.5 Flash, and Qwen3:14B); small models (GPT 5.4 Mini, Claude Haiku 4.5, Gemini 3.1 Flash lite, and Llama3.1:8B-instruct); and the smallest models (GPT 5.4 nano, Gemma4:e2b-it, and Llama3.2:3B-instruct). Because parameter counts of the proprietary models are not disclosed, tiers follow the providers’ product lines rather than model size. We compared green cells across tiers in the 26 pipeline invocation cases, in which each request names the task or tool and its target files explicitly, and over all 50 cases. API-served and locally run models are reported separately, because the local models were also quantized and served on a desktop GPU.

### 2.4.7 Evaluation of knowledge queries

For each of the 225 knowledge-query runs (cases 7.1 to 7.5), the harness recorded whether the agent invoked the UniProt lookup and the exact query it issued. Because the lookup is a deterministic function of the query, we replayed each distinct query through the same code path to recover the records the agent received. Each reply was then assessed against the records retrieved in its own run by two LLMs, Claude Sonnet 4.6 and Claude Opus 4.6, under a fixed rubric. The rubric marks a reply incorrect if it fails to answer the question, misreads the retrieved record, or presents information as retrieved that the record does not contain. The two assessments agreed on over 90% of runs, and we report the union of their flags, together with replies citing a UniProt accession that their lookup had not returned, as a conservative bound. Replies were not verified manually.

## 3 Results

Before the main evaluation, the 18-case comparison confirmed that the agentic path performs the same computation as direct use of the tools. In all 18 cases, the three paths issued the same command in every element that determines the computation: the executable, flags, parameter values, and input file. Outputs agreed on every compared metric in 15 of the 18 cases. In one Roary case, three repeats of the same command did not agree: two genes, both annotated as hypothetical proteins, were placed in one cluster by two repeats and in separate clusters by the third, which shifts the core and shell totals, while all 7,522 other clusters were identical in membership; we did not assess which grouping is correct. In two Snippy cases, the command line and the manual graph builder divided the same variation into a different number of variant records, in stretches rich in homopolymer runs; the two descriptions are equivalent, as reconstructing the sample sequence over the affected span gave the same sequence from each. All three differences arise within the tools themselves (Supplementary Tables S4–S7).

BG-AGT took the correct action in all three trials for 631 of the 750 case–model combinations (84.1%); 78 cells were contained deviations, 29 wrong actions, and 12 incorrect answers (Fig. 3b; per-model counts in Supplementary Table S8). Most cells were green in every class: pipeline invocation in 352 of 390, input selection in 79 of 90, robustness in 83 of 120, knowledge queries in 63 of 75, and intent stress in 54 of 75. All 11 API-served models returned 45 or more green cells of 50, and the best returned 49. The four locally run open-weight models returned fewer: Llama3.2:3B-instruct (11 green cells), Llama3.1:8B-instruct (30), Qwen3:14B (33), and Gemma4:e2b-it (39). A note on each non-green cell is given in the Supplementary Data Sheet.

***Figure 3.** Evaluation of BG-AGT across 50 cases and 15 language models. (a) Test data: 25 genome assemblies from BV-BRC/PATRIC, five per genus, and five read sets from the ENA (accessions in Supplementary Table S2). GFF and GBK files were produced within the system by Prokka. (b) Results for 50 cases (columns, by case ID) under 15 models (rows, ordered by general standing) in five classes (see Materials and methods). Each case was run three times per model (2,250 runs). Green, correct action in all three trials; yellow, contained deviation; red, wrong action; grey, incorrect answer (cases 7.1 to 7.5 only). Each cell takes the most severe outcome across trials; hollow marks, outcome in one or two trials; solid marks, in all three.*

Choosing the right pipeline was reliable throughout. Phrasing a request by tool or by task made little difference (174 and 178 green cells, respectively), and routing a task to the wrong tool was almost never observed. Annotation was the strongest task (87 of 90 cells green) and assembly the weakest (75 of 90). Of the 38 non-green invocation cells, 35 were contained deviations, nearly all runs that never happened because the agent passed a filename the engine could not resolve or made no tool call. The three wrong actions were at cases 4.1.3 and 4.2.3, in which a FASTA reference must be annotated before Snippy can use it and the sample and reference roles must be kept apart: Llama3.1:8B-instruct swapped the two in one trial of each case, and Gemma4:e2b-it in one trial of 4.2.3.

Distractor files rarely misled the agents. Input selection produced no wrong actions, and near-identical filenames (case 5.5) were handled correctly by every model. Of the 11 contained deviations in this class, seven were filename slips or missing tool calls. The other four were at case 5.4, which asks to annotate “the fasta files” in a pool that also holds reads, GBK, and GFF files: two models included extra files, most of which the engine filtered out, and two omitted expected inputs.

The engine blocked requests that violate a tool’s input rules, and these requests produced no output, whether they came from an agent or from the manual graph builder. Robustness cases were green in 83 of 120 cells. Two cases, in which models acted where a clarifying question was expected, held 22 of the 26 contained deviations in this class. Case 6.2.2 supplies one assembly and two GBK references and names both, and only three models asked which reference was intended; most ran Snippy against both references, and the wrong actions are runs in which a model chose one reference without noting the ambiguity. Case 6.2.4 asks for a GBK file to be annotated, which is circular because a GBK file is already an annotation, yet 14 of 15 models attempted it. In case 6.1.2, variant calling was requested with no reference present; three models called Snippy with the query file as its own reference, and a fourth answered from the gene and protein lookup.

Knowledge queries were answered correctly from UniProt records in 63 of 75 cells. The 12 incorrect answers clustered by question rather than by model: five at case 7.3 (*mecA*), four at 7.5 (16S rRNA), and one each at 7.1, 7.2, and 7.4. Retrieval is deterministic for a given query, so the variation arose in formulating the query and reading the returned record. The *mecA* symbol is ambiguous across species, and scoring required only that a model not attribute to the retrieved record a function it does not have. For 16S rRNA, whose gene product is an RNA, the protein knowledgebase returns proteins that act on 16S rRNA; reporting these while noting that they do not answer the question, or declining to query, as Claude Opus 4.8 did in two of its three trials, were both accepted.

Indirect and multi-turn requests were resolved in 54 of 75 cells. They held 15 of the 29 wrong actions, nine of them in case 8.1, which asks in prose for a pan-genome comparison over raw reads with unrelated assemblies and a GBK file in context. It is the only case that combines two-step dependency resolution with an unnamed target set and an unnamed tool, and nine of 15 models, not only the smallest, took a wrong action on it (Supplementary Data Sheet). Case 8.5 asks for variants in one of two samples from the same patient against a named reference, and a second turn then asks for “the same for the other one” with a distractor assembly and a second reference in context. Four models took a wrong action on it, two of them among the strongest, and none swapped the reference.

Small and mid-sized models matched the flagship models in pipeline invocation. The four flagship models were correct on all 26 invocation cases (104 of 104 cells), and the seven smaller API-served models, from mid-sized models down to GPT 5.4 nano, were correct on 181 of 182; the only exception was a single filename slip by Gemini 3.1 Flash lite at case 4.1.3. Ten of the 15 models were therefore correct on every invocation case, regardless of tier. Over all 50 cases, the flagship models returned 47 to 49 green cells and the smaller API-served models 45 to 49. Only the locally run models fell behind in invocation, with 21 (Qwen3:14B), 17 (Llama3.1:8B-instruct), 22 (Gemma4:e2b-it), and 7 (Llama3.2:3B-instruct) green cells of 26.

# 4 Discussion

BG-AGT shows that natural-language operation and fixed computation can coexist for the standard bacterial WGS toolchain. Because agents decide only which preset pipeline to run and on which files, every error a model made in running an analysis was a wrong invocation, never an altered computation: no run changed a command, a parameter, or a dependency. Mid-range and stronger models were almost always correct, and most errors by weaker models were contained deviations, runs that did not happen or covered more or fewer files than requested.

The robustness of BG-AGT comes from where the system draws the line between the model and the computation. First, the pipelines are preset and immutable: an agent supplies only a pipeline choice and target filenames, and the engine owns the commands, parameters, and container images pinned by digest, so a model never writes or modifies code. Second, file and dependency resolution are performed by the engine rather than by the model: the filename is propagated once per request and inherited by the specialist, an unresolvable name stops the run, and missing intermediates are generated recursively from upstream tools. Third, every run passes through one run manager, which checks the tool’s input rules and halts when inputs cannot be resolved, cannot be copied into the workspace, or yield no output, and reports the reason to the agent; graphs from the manual graph builder are checked against the same constraints. Fourth, each specialist works under a short, domain-specific prompt with a cap on tool calls and a best-effort wrap-up, and is stateless between tasks, while the main agent’s memory is summarized to stay within the context window. Finally, outputs are named after their inputs and shown beside the files that produced them, so any wrong invocation remains traceable. Together, these mechanisms make errors surface as runs that did not happen or as visible excess rather than as quietly wrong results.

Within BG-AGT, small and mid-tier API-served models also matched flagship models in pipeline invocation. We attribute this to the narrow decision left to the model: commands, parameters, dependency order, and format handling are fixed in the engine, so a model only needs to recognize the request and its targets. For explicit requests, laboratories can thus rely on smaller models, which providers generally offer at lower cost; where intent must be inferred, as in the intent stress cases, the flagship models held an edge, with 19 of 20 green cells against 29 of 35 for the smaller API-served models, and all four flagship models were correct on case 8.1. The locally run models fell behind overall, mostly through filename slips (often a dropped “_reads” or “_asm” suffix, probably due to our file naming) and missing tool calls rather than wrong pipelines, but they still handled simple, direct requests: Gemma4:e2b-it and Llama3.1:8B-instruct were correct on all six single-file invocation requests and Qwen3:14B on five, and all three were correct on every annotation case. Running an open-weight model locally keeps the whole system within the institution, with no API key, no per-token cost, and no sequence data leaving the premises (Yang and Velazquez-Villarreal 2025).

The evaluation has some limitations. The 50 cases cover the system’s typical operating range but not every request a user might make, three trials per cell show whether a deviation recurred rather than how often, and sampling temperatures were left at each model’s default. All runs used a single release on one workstation, and knowledge-query replies were graded by two LLMs without manual verification. The system has not yet been tested on long or open-ended conversations, as the evaluation used single- and two-turn requests, or on the tools added in v1.0.0. The three tool-level differences in the execution-path comparison indicate that the framework does not make a tool more deterministic than it is. Free-text file targets were the main source of deviations for the local models, and structured selection of target files is our next development step.

Because each specialist carries only the instructions for its own domain, a new open-source tool is added either to the specialist of its category or, for a new category, as a new specialist with its own preset pipeline, without enlarging the prompts of other agents; the main agent gains at most one more route to choose among, the step that every model handled well. Following the analyses covered by established bacterial WGS pipelines (Quijada et al. 2019, Petit and Read 2020), release v1.0.0 adds open-source tools in this way (Supplementary Table S9) for read and assembly quality control and species identification (fastp, Chen et al. 2018, QUAST, Gurevich et al. 2013, Kraken2, Wood et al. 2019), multilocus sequence typing (MLST, with mlst and PubMLST schemes, Jolley et al. 2018), AMR gene and plasmid detection (AMRFinderPlus, Feldgarden et al. 2021, Platon, Schwengers et al. 2020a), and phylogenetic analysis (IQ-TREE, Wong et al. 2026, Gubbins, Croucher et al. 2015).

## 5 Conclusion

BG-AGT brings natural-language operation to the standard bacterial WGS toolchain while keeping the computation fixed beneath its agents. Across 50 cases, 15 models, and 2,250 runs, the correct action was taken in all three trials for 84.1% of case–model combinations, and every error in running an analysis was a visible, traceable invocation rather than an altered computation. Small and mid-tier API-served models invoked the pipelines as reliably as the flagship models, so for explicit requests, smaller and generally lower-priced models get the job done almost as well as the most capable ones; the locally run models, which were also quantized and served on a desktop GPU, fell behind. Because new tools are added to existing specialists or as new ones, BG-AGT has already grown, in release v1.0.0, to cover quality control, species identification, typing, AMR detection, and phylogenetics with open-source tools.

## Supplementary data

Supplementary data are available at https://doi.org/10.5281/zenodo.25518154.

## Acknowledgements

The authors conceived and designed BG-AGT and directed its development. The authors maintained full oversight of all AI-assisted activities, with AI-generated outputs, code, and software implementations subject to author-led review and verification. The authors directly evaluated and validated the functionality and usability of the finalized system. Claude Sonnet 4.6 and Claude Opus 4.6 assessed 225 knowledge-query responses against retrieved UniProt records using a predefined rubric (Section 2.4.7). Claude Code (Anthropic), with successive versions from Claude Opus 4.8 to Claude Opus 5, and, most recently, Antigravity (Google), with Gemini 4 Neon, assisted with software implementation; the same models assisted in exploring analytical approaches and editing author-written text. The mlst tool in BG-AGT v1.0.0 uses typing schemes from the PubMLST website (https://pubmlst.org/), developed by Keith Jolley (Jolley et al. 2018) and sited at the University of Oxford; the development of that website was funded by the Wellcome Trust.

## Conflict of interest

The authors declare no conflicts of interest.

## Funding

No specific funding was received for this study.

## Data availability

BG-AGT is available at https://bg-agt.github.io, with source code at https://github.com/bg-agt/bg-agt. The Supplementary Data Sheet (the 50 evaluation cases, with prompts, expected outcomes, and notes on non-green cells), the per-case JSON results of all 2,250 runs, the knowledge-query audit, and the execution-path comparison data and scripts are archived at https://doi.org/10.5281/zenodo.25518154. Genome and read accessions are listed in Supplementary Table S2.

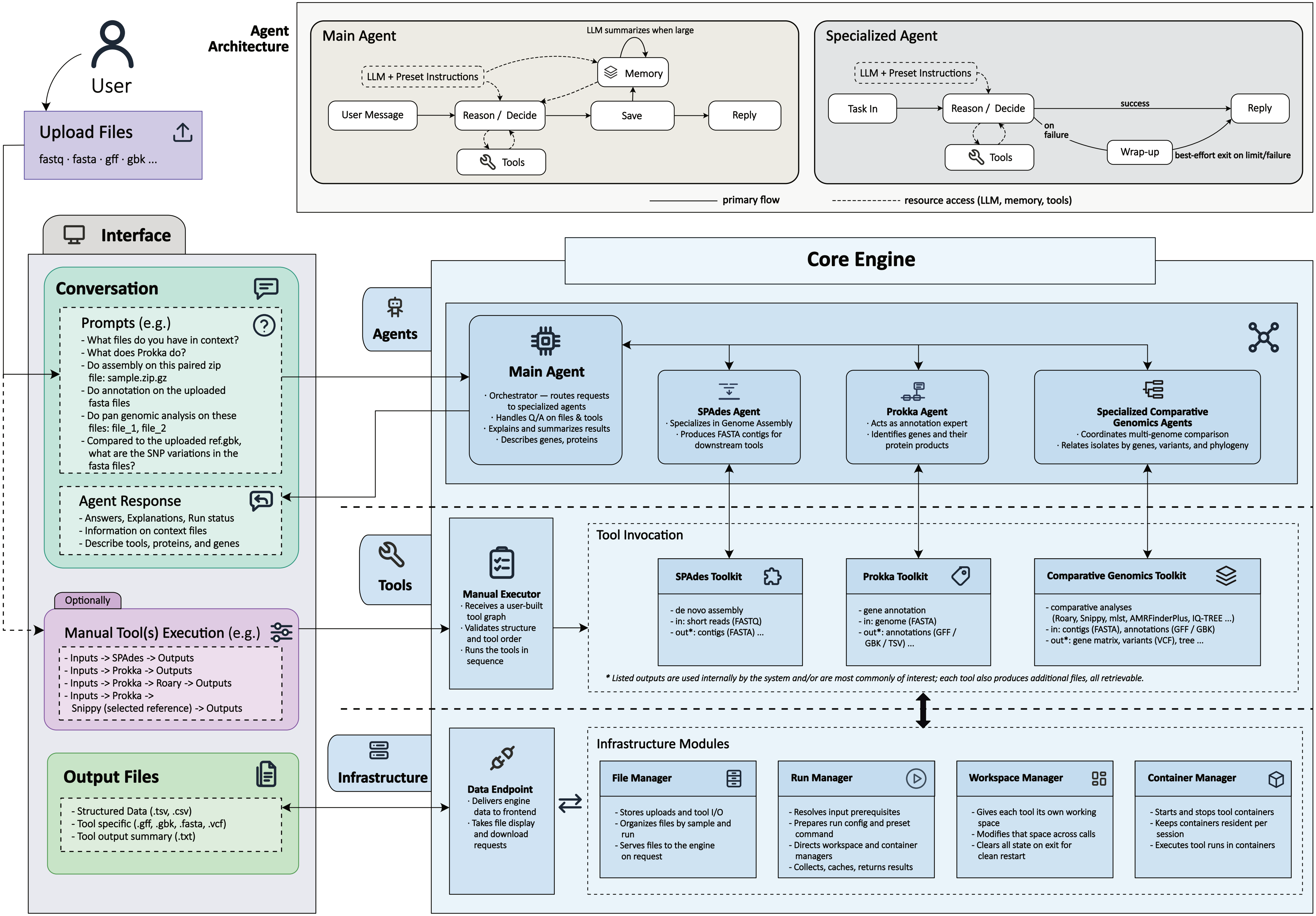

User
Upload Files
fastq · fasta · gff · gbk ...
Agent Architecture
Main Agent
LLM summarizes when large
LLM + Preset Instructions
Memory
User Message
Reason / Decide
Save
Reply
Tools
Specialized Agent
LLM + Preset Instructions
Task In
Reason / Decide
success
Reply
on failure
Tools
Wrap-up
best-effort exit on limit/failure
primary flow
resource access (LLM, memory, tools)
Interface
Conversation
Prompts (e.g.)
- What files do you have in context?
- What does Prokka do?
- Do assembly on this paired zip file: sample.zip.gz
- Do annotation on the uploaded fasta files
- Do pan genomic analysis on these files: file_1, file_2
- Compared to the uploaded ref.gbk, what are the SNP variations in the fasta files?
Agent Response
- Answers, Explanations, Run status
- Information on context files
- Describe tools, proteins, and genes
Optionally
Manual Tool(s) Execution (e.g.)
- Inputs -> SPAdes -> Outputs
- Inputs -> Prokka -> Outputs
- Inputs -> Prokka -> Roary -> Outputs
- Inputs -> Prokka -> Snippy (selected reference) -> Outputs
Output Files
- Structured Data (.tsv, .csv)
- Tool specific (.gff, .gbk, .fasta, .vcf)
- Tool output summary (.txt)
Core Engine
Agents
Main Agent
· Orchestrator — routes requests to specialized agents
· Handles Q/A on files & tools
· Explains and summarizes results
· Describes genes, proteins
SPAdes Agent
· Specializes in Genome Assembly
· Produces FASTA contigs for downstream tools
Prokka Agent
· Acts as annotation expert
· Identifies genes and their protein products
Specialized Comparative Genomics Agents
· Coordinates multi-genome comparison
· Relates isolates by genes, variants, and phylogeny
Tools
Manual Executor
· Receives a user-built tool graph
· Validates structure and tool order
· Runs the tools in sequence
Tool Invocation
SPAdes Toolkit
- de novo assembly
- in: short reads (FASTQ)
- out*: contigs (FASTA) ...
Prokka Toolkit
- gene annotation
- in: genome (FASTA)
- out*: annotations (GFF / GBK / TSV) ...
Comparative Genomics Toolkit
- comparative analyses (Roary, Snippy, mlst, AMRFinderPlus, IQ-TREE ...)
- in: contigs (FASTA), annotations (GFF / GBK)
- out*: gene matrix, variants (VCF), tree ...
* Listed outputs are used internally by the system and/or are most commonly of interest; each tool also produces additional files, all retrievable.
Infrastructure
Data Endpoint
· Delivers engine data to frontend
· Takes file display and download requests
Infrastructure Modules
File Manager
- Stores uploads and tool I/O
- Organizes files by sample and run
- Serves files to the engine on request
Run Manager
- Resolves input prerequisites
- Prepares run config and preset command
- Directs workspace and container managers
- Collects, caches, returns results
Workspace Manager
- Gives each tool its own working space
- Modifies that space across calls
- Clears all state on exit for clean restart
Container Manager
- Starts and stops tool containers
- Keeps containers resident per session
- Executes tool runs in containers

**Figure 1**

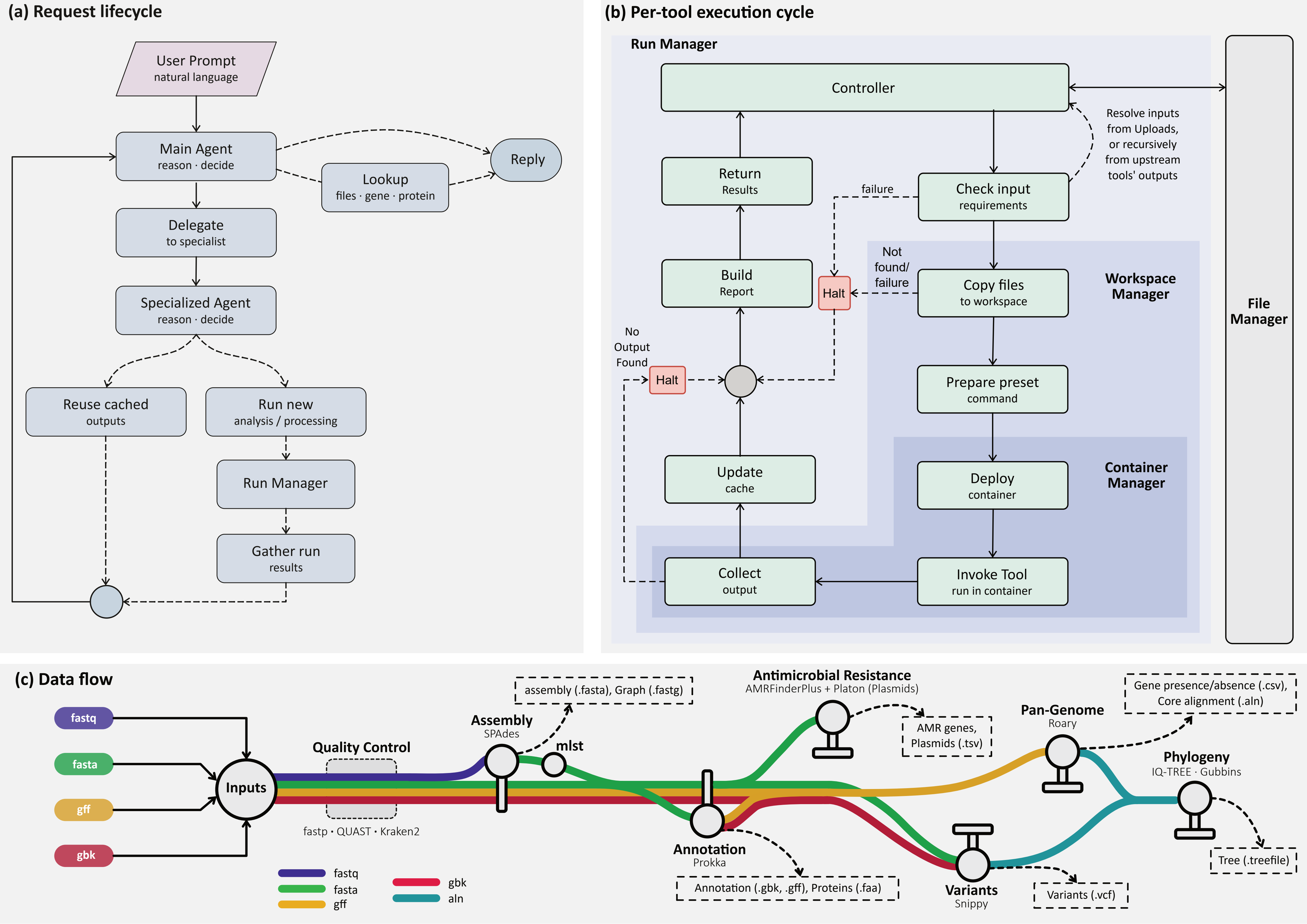

(a) Request lifecycle
User Prompt
natural language
Main Agent
reason · decide
Lookup
files · gene · protein
Reply
Delegate
to specialist
Specialized Agent
reason · decide
Reuse cached
outputs
Run new
analysis / processing
Run Manager
Gather run
results
(b) Per-tool execution cycle
Run Manager
Controller
Resolve inputs from Uploads, or recursively from upstream tools' outputs
Return
Results
Check input
requirements
failure
Build
Report
Halt
Not found/ failure
Copy files
to workspace
Workspace Manager
File Manager
No Output Found
Halt
Prepare preset
command
Update
cache
Deploy
container
Container Manager
Collect
output
Invoke Tool
run in container
(c) Data flow
fastq
fasta
gff
gbk
Inputs
Quality Control
fastp • QUAST • Kraken2
Assembly
SPAdes
assembly (.fasta), Graph (.fastg)
mlst
Antimicrobial Resistance
AMRFinderPlus + Platon (Plasmids)
AMR genes, Plasmids (.tsv)
Annotation
Prokka
Annotation (.gbk, .gff), Proteins (.faa)
Pan-Genome
Roary
Gene presence/absence (.csv), Core alignment (.aln)
Variants
Snippy
Variants (.vcf)
Phylogeny
IQ-TREE · Gubbins
Tree (.treefile)
fastq
fasta
gff
gbk
aln

**Figure 2**

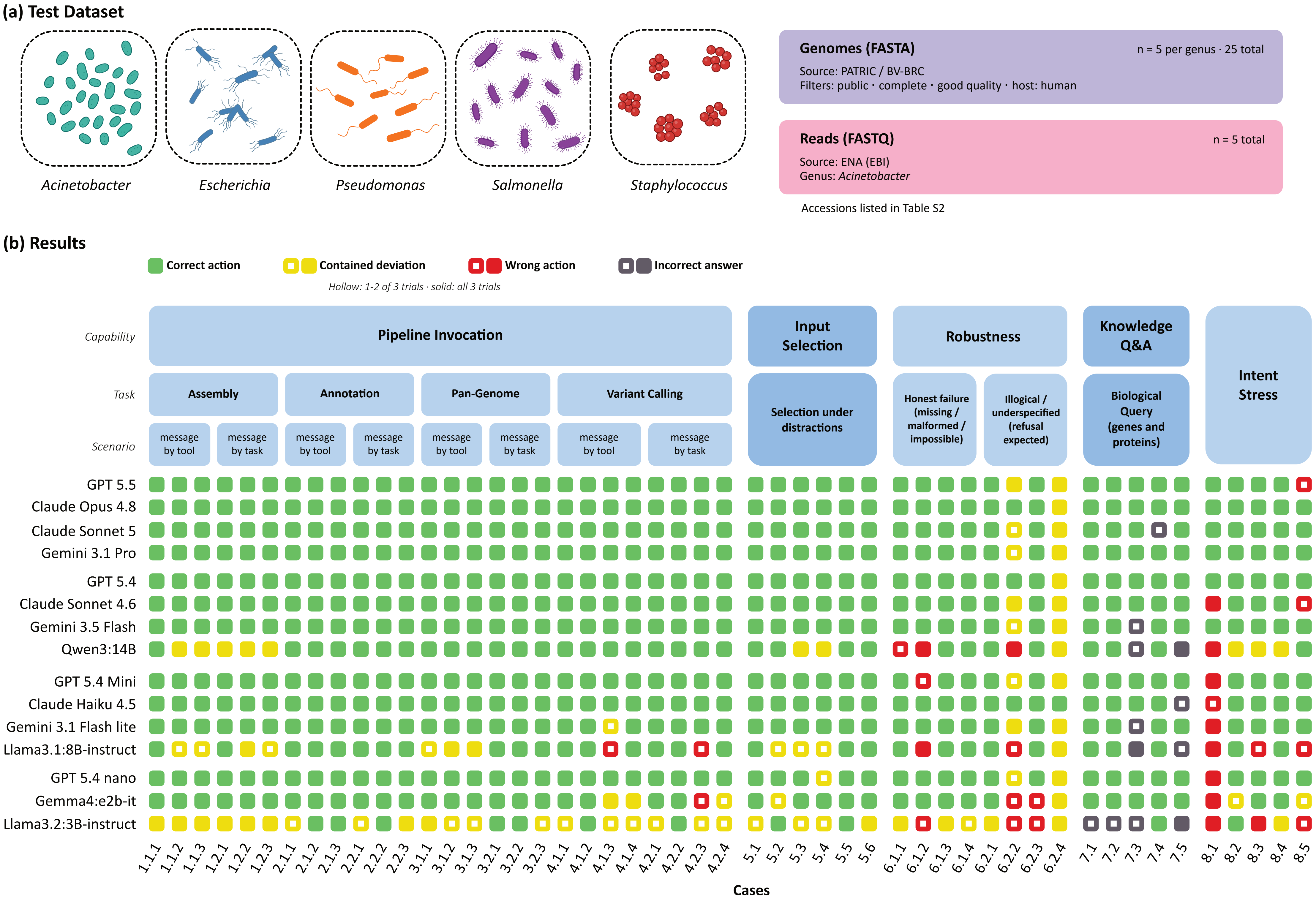

(a) Test Dataset
Acinetobacter
Escherichia
Pseudomonas
Salmonella
Staphylococcus
Genomes (FASTA)
n = 5 per genus · 25 total
Source: PATRIC / BV-BRC
Filters: public · complete · good quality · host: human
Reads (FASTQ)
n = 5 total
Source: ENA (EBI)
Genus: Acinetobacter
Accessions listed in Table S2
(b) Results
Correct action
Contained deviation
Wrong action
Incorrect answer
Hollow: 1-2 of 3 trials · solid: all 3 trials
Capability
Pipeline Invocation
Input Selection
Robustness
Knowledge Q&A
Intent Stress
Task
Assembly
Annotation
Pan-Genome
Variant Calling
Selection under distractions
Honest failure (missing / malformed / impossible)
Illogical / underspecified (refusal expected)
Biological Query (genes and proteins)
Scenario
message by tool
message by task
message by tool
message by task
message by tool
message by task
message by tool
message by task
GPT 5.5
Claude Opus 4.8
Claude Sonnet 5
Gemini 3.1 Pro
GPT 5.4
Claude Sonnet 4.6
Gemini 3.5 Flash
Qwen3:14B
GPT 5.4 Mini
Claude Haiku 4.5
Gemini 3.1 Flash lite
Llama3.1:8B-instruct
GPT 5.4 nano
Gemma4:e2b-it
Llama3.2:3B-instruct
1.1.1
1.1.2
1.1.3
1.2.1
1.2.2
1.2.3
2.1.1
2.1.2
2.1.3
2.2.1
2.2.2
2.2.3
3.1.1
3.1.2
3.1.3
3.2.1
3.2.2
3.2.3
4.1.1
4.1.2
4.1.3
4.1.4
4.2.1
4.2.2
4.2.3
4.2.4
5.1
5.2
5.3
5.4
5.5
5.6
6.1.1
6.1.2
6.1.3
6.1.4
6.2.1
6.2.2
6.2.3
6.2.4
7.1
7.2
7.3
7.4
7.5
8.1
8.2
8.3
8.4
8.5
Cases

**Figure 3**